# SciNA-Bloom: Science-guided AI model for cyanobacterial bloom prediction and quantitative analysis for bloom development and toxicity

**Syed Usama Imtiaz**[1,2], **Mitra Nasr Azadani**[1,2] **and Nasrin Alamdari**[1,2]

[1] Department of Civil and Environmental Engineering, Florida State University, Tallahassee, FL, 32310, USA
[2] Resilient Infrastructure and Disaster Response (RIDER) Center, FAMU-FSU College of Engineering, Tallahassee, FL, 32310, USA

## ABSTRACT

AI for environmental science is crucial for early-warning predictions, quantitative ecological analysis, and contamination modeling. Recently, AI models have improved generalization through large-scale environmental analysis, yet intrinsic interpretability, in particular for microbial models remains elusive. This limitation occurs mainly because microbial proliferation pathways are often latent and environmental sampling observations are poorly available for analysis. Here we developed SciNA-Bloom a science-guided neural architecture that constrains environmental variables to ecological concepts for both quantitative prediction and causal intervention analysis. To support this paradigm, we curated large-scale diverse environmental feature dataset (n=313) in predicting one week ahead cyanobacteria bloom intensity and toxicity detection. Across extensive held-out future-year examples (34,884) from 1,587 lakes, SciNA-Bloom achieved $R^2=0.661$ and average precision of 0.883 and 0.754 for elevated and severe bloom states; during peak bloom season (June-October) $R^2$ reached 0.680 and average precision reached 0.917 and 0.759. With no prior knowledge of bloom state on never seen 206 lakes (i.e. zero-shot test) $R^2$ remained 0.500. We further validated the model in 72 independently withheld lakes to predict field-sampled *microcystin* detection with 0.743 precision and demonstrated that toxicity is not synonymous with bloom intensity. Most importantly, causal inference analysis shows that environmental conditions act in concert for bloom initiation: specifically, when weekly mean air temperature conditions range from $< 20^\circ C$ to $\geq 22^\circ C$ and rainfall activate competing delivery and flushing pathways. Together, these results establish that SciNA-Bloom model elevates environmental understanding for bloom development and prediction to intrinsic domain guided representation for water science modelling. Source code for complete model demo can be found at https://github.com/syusaim/SciNA-Bloom.git

Freshwater algal blooms are intensifying across many of the world’s lakes[1], threatening human health[2] and imposing annual economic losses estimated to exceed US$4 billion in the United States[3]. Their occurrence is promoted by season[4], eutrophication and warming[5,6], but the transition from favorable environmental conditions to an intense bloom is mediated by a living microbial population whose species-specific traits shape competition and bloom development[7]. Importantly at the cellular and population levels, toxic and non-toxic lineages differ in physiology; colonies regulate buoyancy through gas vesicles; cells store and recycle nutrients; and grazers, viruses and heterotrophic partners alter growth and decay[8,9]. Together, these interactions suggest that two lakes exposed to similar weather and watershed pressure can develop different bloom patterns, and that the environmental measurements available at prediction time may not reveal the biological state already established in the water column.

Environmental AI predictive models draws on information from both natural processes and the conditions under which they are observed. At present, water-science and Earth-observation (EO) models increasingly incorporate data-availability indicators and acquisition metadata alongside physical predictors[10,11]. For models intended to support ecological interpretation, predictive accuracy does not by itself establish intrinsic interpretability[12]. Satellite monitoring of cyanobacterial blooms[13] illustrates the distinction: thermal history and watershed loading describe ecological conditions, whereas valid-pixel availability (i.e. compromised data due to cloud cover or land-water mixing) and retrieval quality determine the support for the measured surface signal[14,15]. This challenge demonstrates that models that combine ecological drivers and observation quality in an unrestricted representation may obscure the distinction between conditions favouring bloom development and conditions limiting its observation. For a drinking-water utility, the resulting ambiguity could mean deferring confirmatory sampling because weak observational support is mistaken for low ecological risk, which creates a gap and reduce confidence in using high-performing environmental machine learning for public health tasks (e.g., advisories, intake surveillance, and targeted toxin sampling). Responsible AI require stakeholder engagement and a systematic process from problem formulation to deployment[16]. However, another fundamental challenge constrains the capabilities of existing predictive models in microbial modeling. Across environmental and microbial time-series modelling, strong temporal dependence can make short-horizon states highly predictable while providing limited information about the processes driving system change. In cyanobacterial bloom prediction[17–19], this problem is particularly relevant because bloom states can persist strongly from week to week, and recent bloom observations can carry substantial temporal information into future predictions. In bloom-prone lakes, this persistence can therefore provide substantial predictive skill without necessarily learning the environmental conditions that initiate, intensify or terminate blooms (**Supplementary Fig. 1**).

Concept bottleneck models (CBM)[20] address part of this problem by routing prediction through human-interpretable intermediate variables. However, in the domain of environmental science, reducing concepts to simple numbers (scalars) discards within-mechanism information, whereas unconstrained latent features may allow predictions to bypass the concepts entirely[21], often known as concept leakage. The relevant design problem is therefore not simply to attach ecological labels to a neural network, but to preserve enough state within each named mechanism (while preventing observation-quality variables from redefining ecological meaning). Therefore, there remains a critical need to develop a highly reliable ecological predictive model using broad set of environmental features that can be adapted to many water-science tasks.

To address the aforementioned limitations, in this work we introduce **SciNA-Bloom** (**Sci**ence-guided **N**eural **A**rchitecture for **Bloom** prediction), a science-guided, concept-structured AI model. Here, we illustrate this frame for one-week-ahead cyanobacterial bloom prediction across US lakes, ecologically constrained representation learning and quantitative analysis of bloom development within a single architecture. SciNA-Bloom combines a protected ecological core, in which environmental variables are routed to manually reviewed thermal, light, mixing, hydrological, loading, buffering and drying concepts, with a detached observation-process readout that accounts for satellite reliability without altering the ecological representation. We trained three independently initialized models on 2018-2021 observations, selected checkpoints using 2022 observations from the same lake pool, froze their unweighted ensemble and then opened future-year(2023), unseen-lake and field-*microcystin* outcomes once. After establishing predictive performance (**Fig 1a**), we froze ecological core as an interpretable ecological model to glean causal insights and combined physical-unit contrasts, within-lake time ordering, natural environmental perturbations and field toxin measurements to ask how bloom development, persistence and toxicity differ across environments.

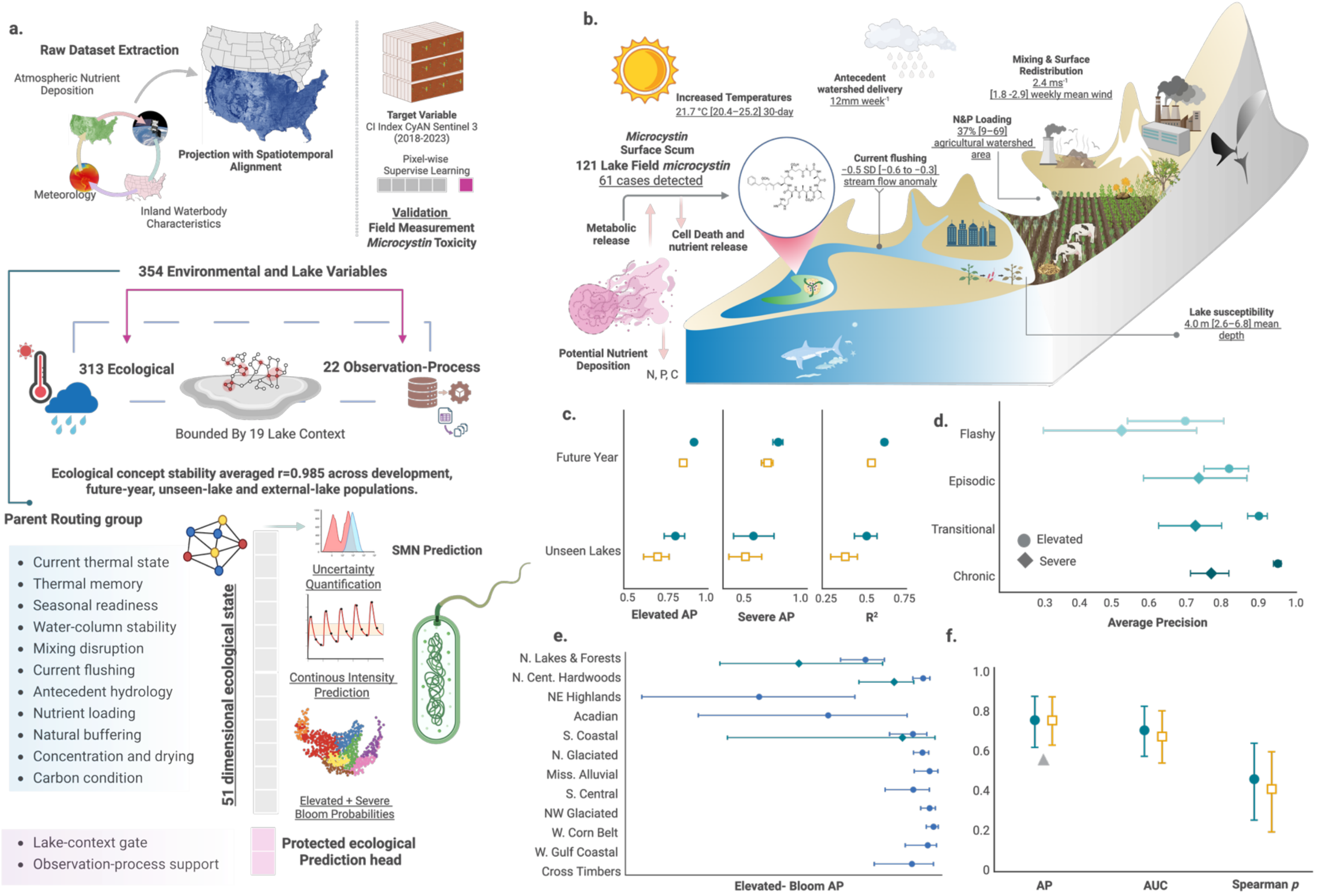

**Fig. 1: SciNA-Bloom architecture, continental prediction and external biological validation: a.** SciNA-Bloom integrates 313 ecological, 19 lake-context and 22 observation-process variables. Ecological features are restricted to 19 concept encoders, with 17 predictive concepts forming the protected ecological representation; observation-process information enters only the detached readout. Mean parent-concept agreement was $r = 0.985$ across evaluated populations. **b.** Lake and watershed conditions associated with July–September severe blooms (15,267 lake-weeks; 765 lakes). Values show lake-equal medians and interquartile ranges. **c.** June - October one-week-ahead performance in the future-year population (16,983 observations; 1,483 lakes) and spatially held-out lakes (4,570 observations; 197 lakes). Points show the SciNA-Bloom model and protected ecological core for elevated- and severe-bloom average precision (AP) and continuous-intensity $R^2$. **d.** Future-year AP across four pre-existing bloom-persistence classes. **e.** Elevated-bloom AP across the 12 EPA Level III ecoregions with greatest lake support. **f.** Independent 2022 NLA validation in the fixed primary cohort (73 lake-dates; 72 withheld lakes; 40 detections). Points show microcystin-detection AP, area under the receiver-operating-characteristic curve (AUC) and Spearman correlation with field concentration; the grey triangle denotes detection prevalence. Error bars in **c–e** are 95% lake-cluster bootstrap confidence intervals; **f** uses 2,000 lake-cluster bootstrap repetitions.

## Science-guided mechanistic learning enables trustworthy one-week-ahead prediction

On extensive held out observations, SciNA-Bloom predicted bloom states in future year both in terms of intensity prediction and classification tasks. On supported weekly observations, $R^2$ was 0.684, compared with 0.472 for the fit-period lake mean and 0.677 for persistence, despite the model receiving no current or previous bloom observations. Across 34,884 observations from 1,587 monitored lakes in 2023, continuous-intensity $R^2$ was 0.661. Average precision was 0.883 for the fit defined elevated class and 0.754 for the severe class (i.e. defined before model evaluation by the 75th and 90th percentiles, respectively, of fit-period log-transformed cyanobacterial intensity).

Elevated blooms occurred in 29.1% of future-year observations and severe blooms in 11.8%. Consequently, these average-precision values were 3.0 and 6.4 times their random-ranking prevalence baselines. Areas under the receiver-operating-characteristic (ROC) curve (i.e. performance of a binary classification model across all possible classification thresholds) were 0.939 for elevated blooms and 0.954 for severe blooms. These results substantiate that the model learned both a continuous intensity gradient and infrequent high-intensity bloom states rather than relying on class prevalence (**Fig. 1c**). Performance strengthened when evaluation was restricted to the period in which cyanobacterial growth and exposure are most consequential. During the prespecified June–October bloom-active period, future-year $R^2$ increased to 0.680, and average precision reached 0.917 for elevated blooms and 0.759 for severe blooms. At the intended seven-day observation interval, $R^2$ was 0.701 and average precision was 0.908 for elevated blooms and 0.766 for severe blooms. The consistency across the all-year locked evaluation, the broad bloom-active period and the exact seven-day subset indicates that the principal result is not primarily driven by winter observations or irregular sampling. It also places the model output on the operational timescale at which water managers can intensify sampling, adjust treatment readiness or communicate bloom risk (**Fig. 1c**).

The ecological representation also transferred to lakes that were absent from model development. Across 8,813 observations from 206 spatially locked lakes, the SciNA-Bloom retained $R^2 = 0.500$, elevated-bloom average precision of 0.740 and severe-bloom average precision of 0.510. Severe-bloom prevalence was 8.8%, so average precision remained 5.8 times the random-ranking baseline. During July–September, when bloom activity peaked, the corresponding values increased to $R^2 = 0.569$ and average precision of 0.850 for elevated blooms and 0.588 for severe blooms. The protected ecological core alone retained $R^2 = 0.350$ on the all-year unseen-lake test. Adding the detached observation-process readout increased $R^2$ by 0.150 and elevated-bloom average precision by 0.115, with lake-cluster confidence intervals excluding zero. The result establishes two complementary insights:(i) environmental mechanisms learning carry transferable information into lakes with no developmental history, and (ii) explicit modelling of observation reliability improves the prediction of the satellite-observed state without rewriting those mechanisms (**Fig. 1c**). In addition, Concept agreement remained stable for transferability test. Mean correlations between learned parent scores and their frozen ecological proxy targets ranged from 0.984 to 0.986 across fit, future-year, unseen-lake and external field sampled observations; the lowest parent correlation was 0.952. These values do not make the proxy targets direct measurements of in-lake processes, but they show that the meaning assigned to the ecological representation did not collapse when the model encountered a new year, new lakes or the field-validation data split. Together this stability defines the model’s trustworthiness more precisely than post-hoc feature attribution alone.

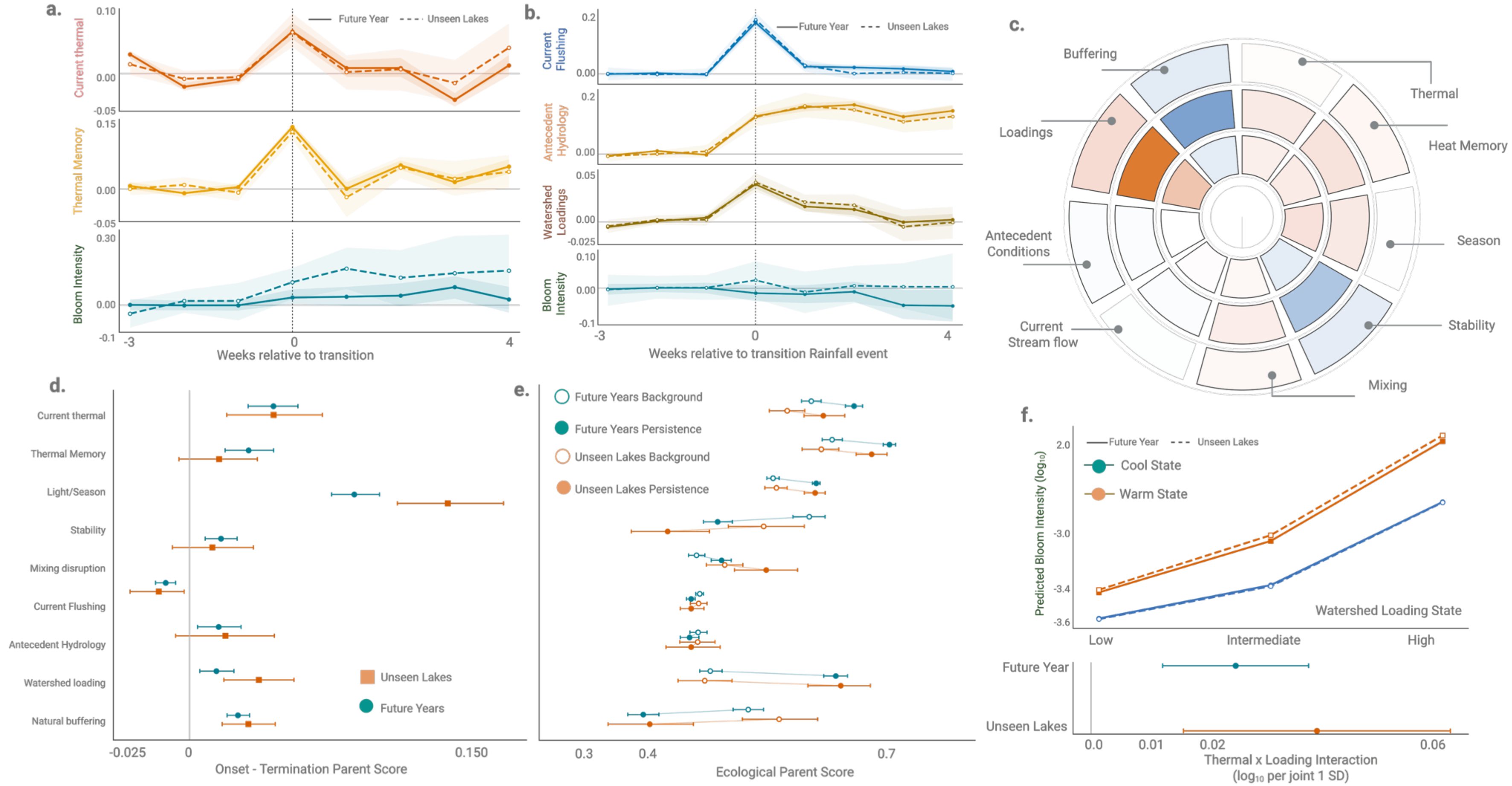

**Fig. 2: Hydroclimatic timing organizes cyanobacterial bloom development, persistence and termination: a.** Event-aligned current thermal state, thermal memory and log10 Cyanobacteria Index around the predeclared transition from weekly mean air temperature <20 °C to ≥22 °C in the future-year (431 events; 839 lakes) and unseen-lake (72 events; 131 lakes) populations. **b.** Current flushing, antecedent hydrology, watershed loading and bloom intensity around extreme rainfall events defined by fit-period EPA Level III ecoregion-by-month 95th percentiles (494 events; 816 future-year lakes and 89 events; 130 unseen lakes). **c.** Bloom-stage environmental-state atlas. Rings show onset-, persistence- and collapse-minus-background contrasts across nine parent mechanisms. Each sector is the arithmetic mean of the separately estimated future-year and unseen-lake contrasts, giving the two populations equal weight. Future-year counts were 895 onset, 6,104 persistence, 921 collapse and 5,482 background observations; unseen-lake counts were 203, 1,257, 210 and 1,885, respectively. Warm and blue indicate positive and negative contrasts; dark borders indicate matching directions in both populations. **d.** Paired onset-to-termination differences (670 episodes from 398 future-year lakes; 167 from 78 unseen lakes). **e.** Parent states during background and persistent blooms: 5,482 and 6,104 observations from 1,000 and 592 future-year lakes, and 1,885 and 1,257 observations from 167 and 84 unseen lakes, respectively. Open and filled symbols denote background and persistence. **f.** Thermal conditionality of watershed loading. Upper curves show frozen ecological-core responses across loading and thermal states; lower points show time-ordered interaction estimates from 16,983 observations in 1,483 future-year lakes and 4,570 observations in 197 unseen lakes. Shading and error bars denote 95% lake-cluster intervals.

## Thermal activation and hydrologic timing structure bloom development

We next tested whether the ecological representation truly identified physically interpretable environmental conditions that preceded changes in bloom intensity. To test this, we performed the natural-perturbation analysis that compared, lake-weeks in which mean weekly temperature crossed from below $20^\circ$C to at least $22^\circ$C with matched observations that did not cross the threshold. Bloom intensity increased after the crossing in every defined evaluation domain. The peak response in the future-year test was approximately 23%(+0.091 log10 units) and 53%(+0.185 log10 units) on spatially locked lakes. The peak bloom state occurred one to three weeks after the crossing, and pre-event bloom trends were not detectably different between compared observations. Bloom risk increased markedly above approximately 20–22 $^\circ$C[22], with comparatively little additional increase above $25^\circ$C. The evidence therefore infers a transferable thermal activation range (**Fig. 2a**). Moreover, the ecological thermal concepts give a complementary view of this response where we used causal analysis conditioned on competing ecological states and earlier bloom intensity. We glean that current thermal state remained positively related to subsequent bloom in the future-year and unseen-lake tests (partial correlations of 0.039 and 0.046, respectively). In addition, thermal memory, i.e. antecedent warm conditions, showed stronger corresponding relationships of 0.067 and 0.057. However, cross-fitted pathway decomposition did not attribute the complete physical temperature effect. Thus, yielding that thermal current and memory conditions capture reproducible components of bloom opportunity, while additional unmeasured biology including genotype composition, colony physiology and microbial interactions probably contributes to the response[23] (**Fig. 2c**).

Current flushing was associated with lower subsequent bloom intensity, whereas earlier wet conditions were associated with higher bloom intensity (future year: −0.0257 and +0.0342 log units; unseen lakes: −0.0379 and +0.0484 log units, respectively). Extreme rainfall activated both pathways, but the immediate net bloom response was negative (−0.0559 log units in the future year)[24]. Current hydrological conditions can therefore dilute, mix or export surface accumulations even while antecedent precipitation creates delayed delivery and hydrological-memory conditions favourable to later growth. This timing-dependent delivery–flushing switch explains that rainfall can precede both bloom enhancement and bloom suppression without requiring contradictory universal effects (**Fig. 2b**).

Watershed loading alone was not consistently associated with bloom intensity across the locked tests. However, its effect was stronger under warm conditions (future year: +0.0267; unseen lakes: +0.0417 log units). Interventions in the frozen ecological core showed the same pattern, with the combination of warm conditions and high loading producing a greater response than either condition alone (+0.297 and +0.323 log units, respectively).These findings indicate that nutrient or source pressure is expressed most strongly when thermal opportunity permits biomass accumulation[25], and connects climate adaptation and watershed management. This is because lowering nutrient pressure may become increasingly consequential as warm periods lengthen (**Fig. 2f**). The natural buffering had a negative ecological relationship and its magnitude varied among EPA ecoregions, depth classes and bloom persistence classes, so buffering should not be treated as a fixed coefficient. This suggests that wetlands, forests and watershed storage can reduce bloom-favourable conditions, although their influence differs among lake settings. (**Fig. 2c**).

## Multi environmental conditions act in concert for bloom persistence

Bloom initiation, persistence and decay occur under different environmental conditions. We therefore compared environmental conditions during bloom onset, persistence, collapse and background periods.. The future-year data contained 895 onset observations, 6,104 persistence observations and 921 decay observations; the unseen-lake data contained 203, 1,257 and 210, respectively. These event counts allowed bloom succession to be examined across a continental panel rather than inferred from a small number of intensively sampled events (**Fig. 2c,d**).

Persistent blooms occupied a distinct ecological state. Relative to background conditions, persistence was associated with greater thermal state, thermal memory and loading, and weaker natural buffering in both evaluation populations (future year: +0.052, +0.070, +0.153 and −0.128; unseen lakes: +0.044, +0.061, +0.165 and −0.157, respectively). Thus, established blooms were characterized by accumulated warmth and loading together with reduced buffering. These environmental states are consistent with bloom persistence integrating thermal history[26], nutrient history[27,28] and biological loss processes over time rather than responding to a single weekly driver[29]. Stage-specific molecular measurements may connect these environmental states to nutrient storage, buoyancy regulation, viral infection, grazing or programmed cell death (**Fig. 2e**). ). Iron-mediated programmed cell death, for example, has been linked in coordinated cyanobacterial bloom collapse[30]. Similarly, multiomics in a marine bloom of the haptophyte Chrysochromulina leadbeateri linked nutrient depletion to mixotrophic activity and toxigenesis. Thus illustrating the value of paired molecular and environmental observations[31]. SciNA-Bloom also predicted large week-to-week changes rather than simply reproducing bloom persistence. For the largest weekly changes, it accurately identified the direction of change in 71.3% of future-year observations and 67.9% of unseen-lake observations. Compared with carrying the previous bloom intensity forward, RMSE decreased by 0.162 and 0.115 log units, respectively. Persistence remained a competitive baseline for ordinary unseen-lake weeks; the advantage applies specifically to large intensifications and declines. This distinction is operationally relevant because abrupt changes, rather than small week-to-week variation, are the events most likely to alter treatment demand, recreation guidance or sampling urgency. We also note that lake and watershed properties modify these dynamics. In highly agricultural watersheds, elevated- and severe-bloom average precision reached 0.924 and 0.783 in the future year and 0.843 and 0.598 on unseen lakes. Shallow lakes (<3 m) also had 0.165 higher elevated-bloom risk than deep lakes (>10 m). Accounting for loading, hydrodynamic and thermal conditions reduced this difference to 0.061, or approximately 63%. This suggests that much of the shallow-lake contrast coincided with greater nutrient contact, whole-water-column mixing and rapid thermal response, although a residual depth-related difference remained (**Fig. 1b**).

## Field microcystin occurrence is not determined by predicted bloom intensity

Satellite-derived cyanobacterial intensity is a scalable indicator of bloom intensity, but toxic and non-toxic populations can produce similar optical signals[32]. Field toxin data are correspondingly scarce because collection and laboratory analysis are costly and intermittent. To test whether the SciNA-Bloom captured an independently measured biological hazard, we used the 2022 NLA, the most recent nationally standardized lake survey with *microcystin* measurements available for this analysis[33]. The analysis matched 73 lake-dates from 72 lakes within three days and contained 40 detections and 33 non-detections (Fig. 3a). erformance remained similar in the strict prospective subset (average precision, 0.755; ROC-AUC, 0.725) and with the ecological core alone (average precision, 0.742). The similar performance of the full model and ecological core indicates that the association with field microcystin was primarily captured by the ecological representation, whereas the detached readout mainly improved prediction of the satellite-observed bloom state. These results constitute biological criterion validation; the model was neither trained nor calibrated to output a probability of toxin detection (**Fig. 1f**).

*Microcystin* occurrence was related to, but not determined by, the predicted bloom state. The elevated class was defined before evaluation as cyanobacterial intensity above the 75th percentile of the fit-period distribution. For each NLA observation, we then applied the preregistered 0.50 decision threshold to the ecological core’s predicted probability of that class. Nineteen of 40 microcystin detections (47.5%) fell below this decision threshold, whereas 10 of 33 non-detections (30.3%) exceeded it. The sensitivity and strict prospective data splits showed the same pattern. This result has a precise interpretation: predicted high biomass increased toxin prevalence, but a binary high-biomass decision did not uniquely identify toxin presence (**Fig. 3a**).

We next examined environmental conditions associated with microcystin detection after accounting for predicted bloom intensity, month and lake characteristics. Greater wind and mixing, weaker water-column stability, warmer conditions, crop-nitrogen intensity, agricultural watershed cover and rainfall approximately one week before sampling were associated with higher detection probability. The leading associations showed the same directions in the sensitivity and strict prospective subsets, although these overlapping subsets assess robustness rather than independent replication. Mixing provided the largest additional predictive information: adding wind and mixing variables increased average precision from 0.637 to 0.765 in the primary cohort and from 0.612 to 0.683 in the sensitivity cohort (**Fig. 3b,c,e**). Agricultural watershed cover showed the strongest physical contrast. Microcystin-detection probability was higher in watersheds with >33.86% agriculture than in those with <3.65% agriculture (adjusted risk difference: 0.510 in the primary cohort and 0.524 in the strict prospective cohort); the sensitivity estimate was positive but imprecise. Because watershed agriculture is not randomized, this association should not be interpreted as an effect of land-use change. Instead, it identifies a high-risk lake setting that may reflect nutrient history, sediment legacy and unmeasured water chemistry. Rainfall timing also mattered: rainfall one week before sampling was positively associated with detection, whereas same-week rainfall and the 14-day total were not. This pattern supports further investigation of post-storm toxin risk in loaded watersheds but does not identify the transported material or biological mechanism (**Fig. 3f**).

Unlike bloom intensity, microcystin detection showed no discrete threshold at 22 °C. Atmospheric nitrogen form showed no consistent association with microcystin detection. Declining predicted blooms were also not associated with greater toxin detection, providing no evidence for a general increase in microcystin during bloom collapse. Thermal memory and recent nitrogen showed an antagonistic rather than synergistic relationship after accounting for predicted biomass and lake context. Finally, several environmental associations persisted after NLA sampling, suggesting sustained environmental conditions rather than specific pre-sampling triggers. Together, these negative results limit the interpretation of the toxin associations and identify measurements needed in future studies, including dissolved and particulate microcystin, toxigenic genotype abundance and depth-resolved colony biomass.

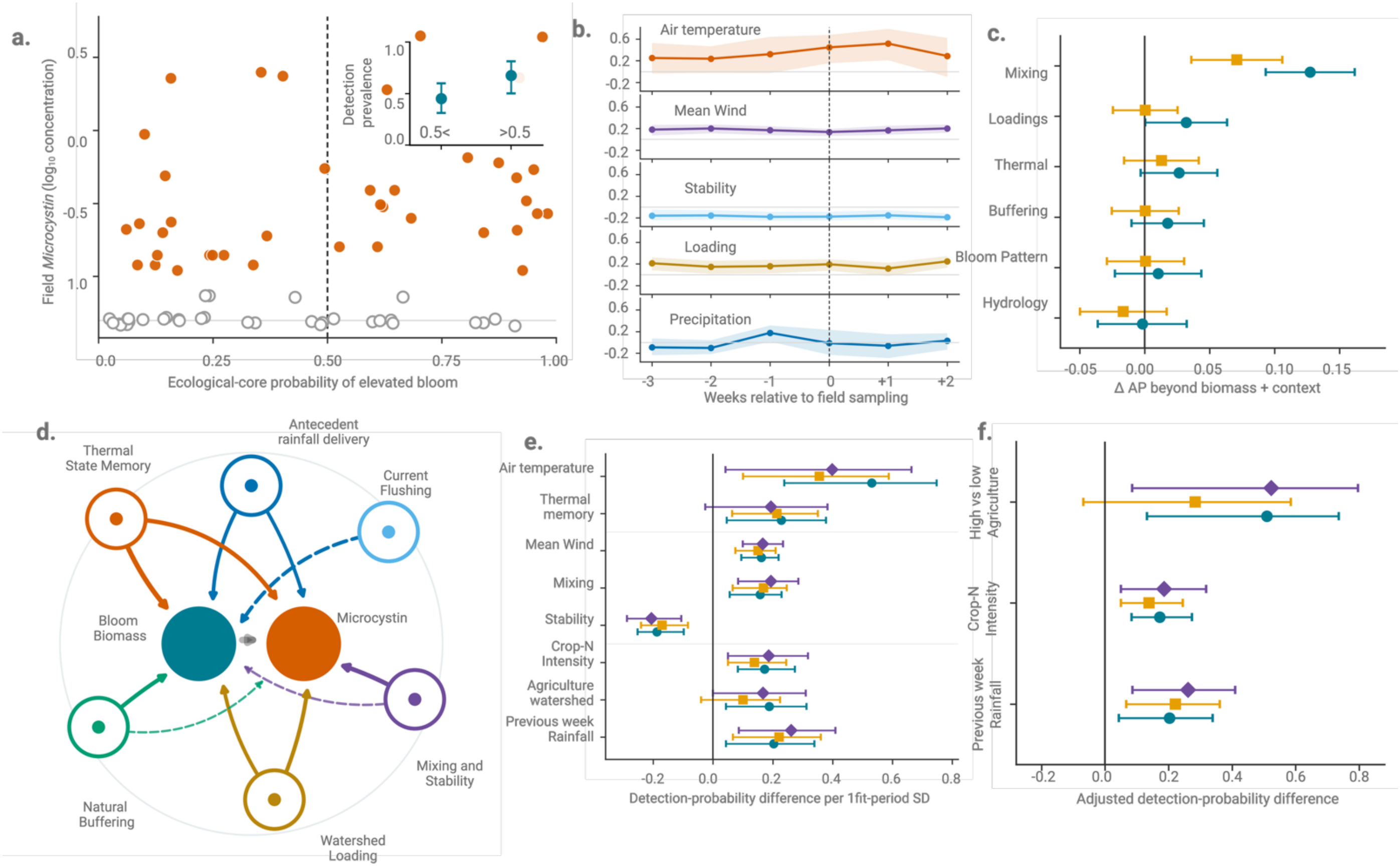

**Fig. 3: Field microcystin occurrence is coupled to, but not determined by, predicted cyanobacterial bloom biomass: a.** Log10 field microcystin concentration versus the ecological core’s probability of the fit-defined elevated-bloom class in the fixed primary cohort (73 lake-dates from 72 withheld lakes; 40 detections and 33 nondetections). Filled orange and open grey points denote detections and nondetections, respectively; nondetections are displayed near a common plotting floor. The dashed line marks the fixed 0.50 elevated-bloom threshold, not a toxin or health threshold; the inset shows detection prevalence with Wilson 95% confidence intervals. **b.** Biomass-conditional associations with microcystin detection in the primary cohort from three weeks before to two weeks after field sampling. Effects are expressed per fit-period standard deviation after adjustment for the ecological-core bloom estimate and lake context; ribbons show 95% lake-cluster bootstrap intervals. **c.** Change in average precision after adding each environmental family to a baseline containing the ecological-core bloom estimate and lake/seasonal context. Teal circles and amber squares denote primary and sensitivity cohorts; error bars are standard deviations across 20 repeated lake-grouped cross-validation runs. **d.** Evidence atlas linking environmental forcing, ecological mechanisms, bloom biomass and field microcystin. Solid and dashed paths denote replicated directional evidence and context-dependent or partial pathways, respectively; the grey arrow denotes biomass–microcystin coupling. This is an evidence synthesis, not an intervention-level causal graph. **e.** Biomass-conditional microcystin-detection associations in the primary, sensitivity and strict prospective cohorts. Effects are detection-probability differences per fit-period standard deviation with 95% lake-cluster bootstrap intervals. Teal circles, amber squares and purple diamonds denote the three cohorts, respectively. **f.** Adjusted detection-probability contrasts for high versus low agricultural watershed area and one-standard-deviation increases in crop-N intensity and preceding-week rainfall; symbols follow **e** and error bars are 95% lake-cluster bootstrap intervals. The sensitivity and prospective cohorts contained 87 lake-dates from 86 lakes and 57 from 56 lakes, respectively.

## Discussion

A frozen SciNA-Bloom predicted continuous cyanobacterial intensity and high-intensity warning states one week ahead without using current or previous bloom observations. Its ecological core transferred to a future year and to lakes absent from development, while a detached observation-process readout improved satellite-state prediction without changing ecological meaning. The same ecological representation discriminated field *microcystin* in a nationally standardized data split that was excluded before preprocessing and training. This sequence addresses a central limitation of environmental artificial intelligence in harmful algal bloom modeling: high predictive accuracy becomes more useful for public-health decisions when the model separates ecological evidence from measurement reliability and when the ecological representation survives independent biological testing. The mechanism analyses replace a universal driver ranking with a temporally structured account of bloom development. Crossing from below $20^\circ$C to at least $22^\circ$C marked a reproducible activation of bloom intensity, while accumulated thermal memory described the environmental state in which blooms persisted. Rainfall activated both delivery and flushing programs; short-horizon suppression often indicated that washout, dilution or mixing outweighed delivery, whereas antecedent wetness remained positively associated with later bloom conditions. Loading showed limited transportability as an isolated main effect but amplified bloom response under warm conditions. Persistent blooms combined thermal accumulation and loading with diminished buffering. These findings explain why similar nutrient or weather perturbations do not produce identical outcomes across lakes: the effect of a forcing depends on the ecological state through which it is expressed.

The field-toxin analysis extends this framework beyond intensity. The dataset was necessarily smaller than the satellite panel because national toxin measurements are sparse, yet the primary endpoint was balanced enough to contain 40 detections and 33 nondetections, and the data split was independent of every fit-dependent decision. The analysis showed that high predicted bloom probability enriches toxin occurrence but is not sufficient to identify it. Mixing and watershed loading added external information after conditioning on predicted biomass, whereas a discrete toxin-temperature threshold, nitrogen-form effect and falling-bloom enrichment were not supported. The results should therefore guide surveillance rather than be treated as a calibrated toxin-warning model: predicted biomass identifies broad risk, and field sampling remains essential where mixing, recent rainfall and watershed pressure indicate possible biomass–toxicity decoupling.

The causal interpretation remains bounded by the observational design. Time ordering, within-lake contrasts, cross-fitting, future-exposure controls, natural environmental perturbations and locked-domain replication reduce several alternative explanations, but they cannot remove all time-varying confounding or substitute for intervention. The strongest next experiment is a factorial manipulation of temperature, nutrient loading and flushing with measurements of depth-integrated biomass, colony structure, dissolved oxygen and dissolved and particulate microcystin. A second experiment should vary wind-driven mixing across water-column depths to distinguish true biomass loss from vertical redistribution of buoyant colonies.

These tests would move the present directional mechanism candidates toward intervention-level evidence. The model is not only a predictor and the concepts are not only explanations attached after training. Together they provide a reproducible instrument for identifying when predictions are ecologically supported, where they are limited by observation quality, which environmental pathways transfer among lakes and when field toxin measurements depart from predicted biomass. This combination provides a practical basis for trustworthy bloom surveillance and a testable framework for advancing the ecology and microbiology of cyanobacterial harmful algal blooms.

# Methods

## Study population and cyanobacterial target

We assembled 272,147 lake-week observations from 2,198 satellite-resolved lakes in the conterminous United States for 2018-2023. We used the EPA weekly CyAN Sentinel-3 OLCI product at 300-m spatial resolution; lakes were retained when at least one valid CyAN water pixel was available. Lake area, volume, mean depth, discharge and water residence time were obtained from HydroLAKES[34]. Weekly cyanobacterial intensity was represented by the lake-level Cyanobacteria Index ($CI_{cyano}$) from the merged Sentinel-3A and Sentinel-3B Ocean and Land Colour Instrument product distributed through the Cyanobacteria Assessment Network[35]. $CI_{cyano}$ is an optical measure of near-surface cyanobacterial abundance[36]; it was analysed after log10 transformation and was not treated as a direct measurement of microcystin. Environmental and lake variables available in week $t$ were paired with $CI_{cyano}$ in the following lake-week, defining the one-week-ahead prediction task. Warning-state labels were fixed from the fit-period target distribution. The 10th, 75th and 90th percentiles were −3.650, −2.516 and −2.065, corresponding to $2.24 \times 10^{-4}$, $3.05 \times 10^{-3}$, $8.60 \times 10^{-3}$ CI units, respectively. No current or previous $CI_{cyano}$ value, bloom label or target-derived residual was supplied to the model.

## Environmental and lake measurements

We combined weekly meteorology, lake physics, hydrology, atmospheric conditions, watershed land cover and lake morphometry. gridMET and Daymet supplied temperature, precipitation, radiation and related meteorological fields[37,38]. ERA5 and ERA5-Land supplied lake temperature, mixed-layer depth, wind, runoff, soil-water and atmospheric variables[39,40]. Watershed composition was represented by the Cropland Data Layer[41] and National Land Cover Database. MODIS land-surface temperature[42] and MAIAC aerosol products supplied additional surface and retrieval information[43]. Source products, units, native resolution and lake-week aggregation are listed in Supplementary Table S1. Predictors were assigned to three non-overlapping groups. Ecological variables described hydroclimate, watershed pressure and lake state. Nineteen lake-context variables described persistent or slowly varying properties that could modify ecological responses. Twenty-two observation-process variables described temporal availability, observation spacing, valid-pixel support and atmospheric retrieval conditions. The complete variable lists are provided in Supplementary Tables S3 and S4.

## Development and evaluation sets

We identified all project lakes that overlapped the 2022 National Lakes Assessment (NLA) before model development. All observations from the 121 overlapping lakes were set aside across every study year, contributing 19,575 satellite lake–week observations that were not used for feature statistics, concept calibration, gradient updates or checkpoint selection. The remaining observations were divided by lake and year into fit (130,960 observations), temporal-development (37,059), spatial-development (8,842), temporal- locked (34,884), spatial-locked (8,813) and excluded pre-2022 spatial observations (32,014). Fit observations supplied all preprocessing statistics and model gradients. Temporal-development observations selected checkpoints. Spatial-development observations quantified transfer during development. Temporal-locked and spatial-locked outcomes were held outside model development and used for the final predictive evaluation. The complete split contract and lake counts are given in Supplementary Table S2.

## Feature construction

We manually reviewed each base variable and its assignment to concepts. Dynamic variables received same-lake histories only when they showed temporal variation in the fit data; static lake attributes remained current values. Supported lag windows were 5–14 days for lag 1, 10–35 days for lag 2, 21–49 days for lag 4 and 45–95 days for lag 8. A value outside the relevant window was marked unavailable. Selected variables also received first differences, three- and eight-observation exponentially weighted histories and fit-month anomalies. For span $s \in \{3, 8\}$,

$$\mathrm{EWMA}_{i,t}^{(s)} = \alpha_s x_{i,t} + (1 - \alpha_s)\mathrm{EWMA}_{i,t-1}^{(s)}, \qquad \alpha_s = \frac{2}{s+1}. \quad (1)$$

Monthly anomalies were calculated from calendar-month means estimated in the fit set. Missing processed values were replaced by the corresponding fit median, and all features were centred and scaled with fit-only means and standard deviations. This procedure produced 440 processed features in a fixed reviewed order. Detailed transformation eligibility and missingness handling are provided in Supplementary Methods.

## Ecological programs and deterministic targets

We organized the ecological variables into 19 named leaf programs grounded in cyanobacterial physiology and lake ecology. The programs represented current warmth, heat extremes, thermal memory, incoming light, seasonal readiness, water-column stability, wind and deep-mixing disruption, current and antecedent hydrology, watershed loading, natural buffering, drying and concentration, and carbon condition. Seventeen programs entered the ecological prediction head; hydrologic recovery/drying and carbon condition were retained for diagnostic reporting. The predictive programs were summarized by ten parent mechanisms: current thermal state, thermal memory, light and seasonal readiness, stability, mixing disruption, current flushing, antecedent hydrology, loading, natural buffering and concentration/drying. Supplementary Table S3 gives the complete ontology, feature membership and ecological rationale. Concept targets were calculated from environmental measurements without bloom or microcystin outcomes. Features were oriented so that increasing values represented more of the named process. Derived features from the same measured quantity were combined first, limiting the influence of repeated lags or moving averages. For program $c$ and physical-quantity group $q$,

$$G_{i,cq} = \frac{\sum_{j \in q} w_{cj} o_j \tilde{x}_{ij}}{\sum_{j \in q} w_{cj}}, \quad (2)$$

where $o\ j \in \{-1, +1\}$ is the reviewed orientation and $wc\ j$ is the target weight. Group scores were averaged, standardized with fit-only constants and transformed to (0, 1) with a logistic function. Seasonal readiness combined local day length, cyclic day-of-year phase, hydrological-season phase and a low-weight June–October prior. Parent targets were confidence-weighted means of their active leaves.

## Science-guided Neural Architecture for Bloom prediction

The SciNa-Bloom comprised a protected ecological core and a detached observation- process readout. Each ecological encoder received only the features assigned to one named program. A trainable softmax vector combined those features, and two SiLU layers with dropout 0.08 produced one supervised scalar and two concept-confined state dimensions. The three-dimensional output retained within-program variation without opening a direct route from the complete feature vector to the prediction head. 14 Lake context modified each predictive program through a bounded multiplicative gate and scalar shift. Seventeen context-modulated program blocks formed a 51-dimensional ecological representation. A 128–64- unit SiLU head returned the mean and standard deviation of log10 bloom intensity and logits for elevated, severe and low-tail states. The final readout received the 22 observation-process variables, the 19 context variables, five ecological outputs and ten parent states. Ecological outputs and parent states were detached before entering this component. A 96–48-unit SiLU network returned bounded corrections to the ecological mean, variance and class logits. The network parameters 42,608 encoders +15,917 B2 head/context +10,373 and total to 68,898. Observation-process variables therefore changed the final satellite-observation prediction without modifying the ecological encoders or ecological head. The complete architecture, dimensions and encoder assignments are reported in Supplementary Tables S4.

## Training and fixed ensemble

Three models were trained from random initialization with seeds 4301, 4302 and 4303. Ecological encoders were pretrained for 30 epochs, followed by 260 joint epochs; batch size was 4,096. AdamW was used with weight decay 10−4. The pretraining learning rate was 7 × 10−4; joint learning rates were 8 × 10−4 for the prediction heads and 2 × 10−4 for the ecological encoders. The objective combined continuous Smooth-L1 loss, Gaussian negative log-likelihood, weighted binary cross-entropies for elevated, severe and low-tail states, severe-intensity loss, leaf-target supervision and parent-target supervision. Every five epochs, temporal-development predictions were ranked by

$$U = R^2 + 0.20\,\mathrm{AP}_{\mathrm{elevated}} + 0.15\,\mathrm{AP}_{\mathrm{severe}} + 0.05\,\mathrm{AP}_{\mathrm{low-tail}}. \tag{3}$$

A checkpoint was retained only when pre-specified leaf and parent alignment criteria were met. The three selected seed predictions were combined by an unweighted arithmetic mean. Functional tests confirmed that perturbing observation-process inputs left the ecological output unchanged, and a readout-only loss produced zero gradients in the ecological encoders and ecological head.

## Predictive evaluation

The fixed ensemble was evaluated on temporal-locked and spatial-locked observations after model selection was complete. Continuous performance was summarized by $R2$, root-mean-square error, mean absolute error and Gaussian negative log-likelihood. Warning-state performance was summarized by average precision, receiver-operating-characteristic area, Brier score and log loss. Sensitivity and specificity used the fixed 0.50 probability threshold. Confidence intervals were estimated by resampling complete lakes with replacement for 300 repetitions; paired SciNA-BLOOM and ecological-core differences used the same resamples. All-year temporal-locked and spatial-locked estimates were the primary predictive evaluations. June–October, exact-seven-day, monthly, bloom-persistence-class, morphometric, watershed and confidence-coverage analyses used the same fixed predictions. Large weekly changes were compared with last-observation persistence, two-step momentum, fit-lake mean and global fit mean. Previous bloom observations were used only to define evaluation strata and baselines.

## Environmental mechanism experiments

To identify environmental conditions preceding bloom change, we analysed deterministic parent scores and unscaled physical variables after the predictive model had been fixed. Within-lake models related the current 15 environmental state to the next supported bloom observation after removing time-invariant lake differences. Exact-seven-day first-difference models compared weekly changes in environmental state with weekly changes in bloom intensity. Six interactions were specified before testing: thermal state by seasonal readiness, thermal state by loading, loading by residence time, current flushing by loading, drying by loading and stability by thermal state. Benjamini–Hochberg correction[44] was applied within each analysis family at $q$ = 0.10. For orthogonalized estimates, exposure and outcome nuisance functions were fitted in lake-disjoint folds[45]. The coefficient was calculated from held-out residuals,

$$\hat{\theta} = \frac{\sum_i \left(A_i - \hat{m}(X_i)\right)\left(Y_i - \hat{g}(X_i)\right)}{\sum_i \left(A_i - \hat{m}(X_i)\right)^2}, (4)$$

with uncertainty clustered by lake. Future environmental values were evaluated as temporal controls.

Four environmental transitions were examined: rainfall above the fit-period 95th percentile within ecoregion and month, streamflow anomaly crossing to at least +2 standard deviations, mean wind crossing to at least 5 m s−1, and weekly temperature crossing from below 20 ◦C to at least 22 ◦C. Environmental programs and bloom intensity were followed from three weeks before to four weeks after each transition. Comparison observations were overlap weighted using pre-event bloom, trend, season, lake properties and preceding environmental states. Each estimate included pretrend tests, effective sample size and 500 lake-cluster bootstrap repetitions. Pre-specified environmental-program-to-bloom links were tested at lags 0–3 with momentary conditional independence and role-wise false-discovery-rate correction[46]. Compact physical and pathway networks were analysed with PCMCI+[47], and LPCMCI[48] was used as a latent-confounding sensitivity analysis. Causal interpretation of observational time-series analyses depends on the assumptions of the selected method[49]. Model interventions, time-ordered associations, conditional-independence tests and environmental transitions were retained as separate evidence types.

## Bloom-stage comparisons

We classified supported same-lake transitions as onset, persistence, collapse or background. Onset crossed from below to above the fit-defined elevated threshold; persistence remained above the threshold; collapse crossed from above to below; background remained below. Environmental programs were aligned to these transitions and summarized with lake-cluster intervals. Physical contrasts were reported at fixed temperature, wind, precipitation, streamflow and depth values defined in Supplementary Methods. Lake depth was treated as an effect modifier, and sequential adjustment of shallow–deep differences was reported as explanatory attenuation.

## Field microcystin evaluation

The 2022 NLA supplied the independent field-microcystin measurements. The 19,575 NLA-external records described satellite lake-weeks from the 121 excluded project lakes; they were not 19,575 field toxin samples. After applying the fixed matching rule, the primary field evaluation contained 73 matched lake-dates from 72 lakes, including 40 detections and 33 nondetections. This distinction between satellite observations and field samples is summarized in Supplementary Table S2. Microcystin records were grouped by lake and sampling date. The primary specification retained the maximum concentration per lake-date and matched each field date to the nearest project observation within ±3 days. The sensitivity specification used the median concentration and a ±7-day window, yielding 87 lake-dates from 86 lakes. A prospective subset retained only project observations on or before field collection within three days. Detection was the primary endpoint; continuous criterion validity used Spearman and Kendall correlations 16 with log10 concentration. Lake-cluster bootstrap intervals used 2,000 repetitions. Model probabilities were not recalibrated as toxin probabilities. To examine microcystin occurrence at comparable predicted bloom intensity, we retained the ecological core’s continuous intensity estimate and adjusted for cyclic month, mean depth, lake area, residence time and latitude. Forty-five pre-specified physical and ecological exposures were evaluated three, two and one weeks before sampling, during the matched week, and one and two weeks after sampling. Future values served as temporal controls. Fixed augmented inverse-probability-weighted contrasts and lake-grouped cross-validation assessed thermal, hydrological, loading, mixing, buffering and bloom-trajectory information beyond predicted biomass. The complete exposure registry, overlap criteria and secondary analyses are provided in Supplementary Methods.

## Software and data resources

Analyses were implemented in Python using PyTorch[50], NumPy, pandas, scikit-learn, SciPy and statsmodels GPU-accelerated linear algebra used float64 and was checked against CPU calculations. The released project includes model-index files, selected checkpoints, ensemble predictions, evaluation scripts and figure source data.

## Data availability

The satellite, meteorological, hydrological, lake, watershed and National Lakes Assessment source datasets are publicly available from their respective providers. We have provided all complete processed source-data workbooks underlying each figure, the frozen split and concept manifests, and the external-validation cohort in a permanent repository.

## Code availability

The code and all data for reproducibility is available at https://github.com/syusaim/SciNA-Bloom.git

## Author contributions

N.A and S.U.I. designed the study. S.U.I. developed the SciNA-Bloom, wrote the software, performed the experiments and all analyses, and produced the figures. S.U.I. assembled and curated the data. S.U.I. wrote the original draft, and N.A. and M.N.A. reviewed and edited the manuscript.

## Competing interests

The authors declare no competing interests.

# Supplementary Information

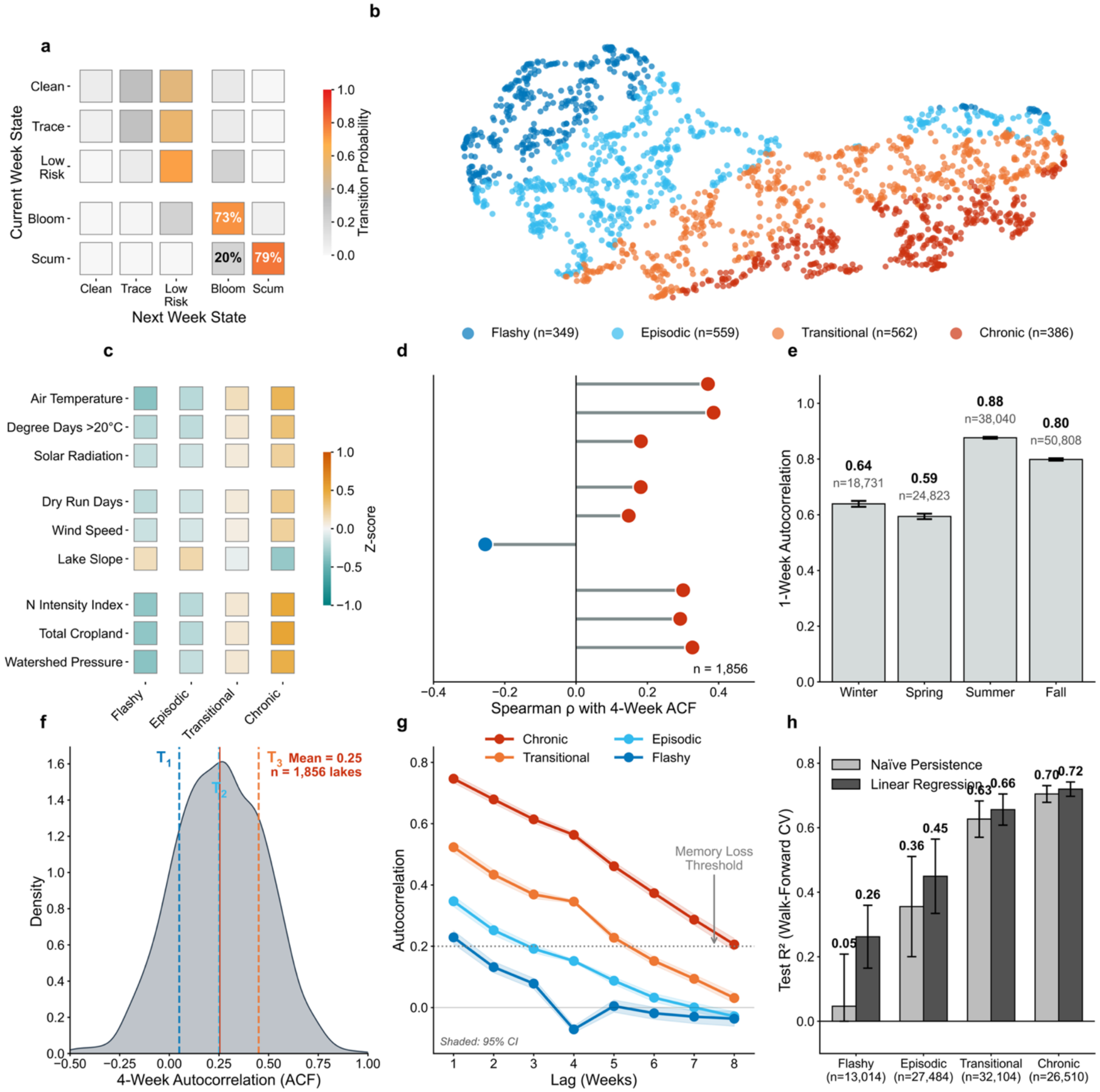

**Supplementary Fig. 1 | Persistence of cyanobacterial bloom dynamics across CONUS lakes.** **A.** Week-to-week transition probabilities among five WHO-derived cyanobacterial severity states (Clean, Trace, Low Risk, Bloom, Scum), showing strong short-term persistence once bloom conditions are established. Bloom and Scum states exhibit the highest self-transition probabilities, indicating that severe conditions often persist from one week to the next. **B.** Two-dimensional embedding of lake-level temporal behavior showing four persistence classes identified from autocorrelation structure: Flashy, Episodic, Transitional, and Chronic. **C.** Standardized environmental characteristics associated with each class. Chronic lakes are associated with warmer, more nutrient- and cropland-influenced settings, whereas Flashy lakes are more strongly associated with steeper, more hydrologically responsive settings. **D.** Spearman correlations between lake characteristics and 4-week autocorrelation (ACF), identifying the dominant environmental correlates of bloom persistence. **E.** Seasonal variation in 1-week autocorrelation, with the strongest persistence observed in summer and fall. Error bars indicate uncertainty around the seasonal mean. **F.** Distribution of lake-specific 4-week ACF values across 1,856 lakes, with empirical thresholds $T_1$, $T_2$, and $T_3$used to define Flashy, Episodic, Transitional, and Chronic persistence classes. **G.** Autocorrelation decay curves by persistence class across weekly lags, showing rapid memory loss in Flashy lakes and prolonged temporal dependence in Chronic lakes. The grey line marks the memory-loss threshold. Shaded regions indicate 95% confidence intervals. **H.** Walk-forward forecasting performance by persistence class for naïve persistence and linear regression baselines. Persistence alone performs well in Chronic lakes but poorly in Flashy lakes, whereas environmental predictors provide the largest gains in intermediate and weak-memory settings.

## Data sources, aggregation and scientific role

**Table S1:** Source datasets and spatiotemporal resolution. Exact provider versions and accessions will be checked against the archived source registry before submission.

| Dataset family | Representative variables | Native or reported resolution | Project aggregation | Scientific role |
|---|---|---|---|---|
| **Satellite cyanobacterial product** | Cyanobacterial intensity index, valid-pixel support and observation-quality variables | Satellite overpass; water-pixel scale | Lake-week response and observation-process summaries | Continuous bloom target, fit-defined warning states and observation reliability |
| **Meteorological forcing** | Air temperature, precipitation, radiation, vapour pressure and wind | Gridded daily or sub-daily products | Weekly means, sums, extrema, lags, moving averages and fit-month anomalies | Thermal, light, drying, mixing and hydrological concepts |
| **Lake thermal and mixing state** | Mixed-lake temperature and mixed-layer depth | Gridded lake model, daily | Lake-week current and antecedent summaries | Thermal memory and deep-mixing disruption |
| **Hydrology** | Streamflow, runoff and flow anomaly | Catchment or reach time series | Lake-week current and lagged summaries | Current flushing, antecedent wetness and delivery |
| **Lake morphometry** | Area, mean depth, volume, shoreline and residence time | Static lake attributes | One value per lake | Bounded context modification and stratified reporting |
| **Watershed land cover and source pressure** | Agriculture, developed land, forest, wetland and crop-nitrogen intensity | Annual or static spatial layers | Watershed fractions or intensities linked to each lake | Loading, buffering and external risk stratification |
| **Soil and terrestrial water state** | Soil moisture, evapotranspiration and dryness variables | Gridded daily or weekly | Lake-week summaries and anomalies | Drying, recovery and concentration concepts |
| **EPA ecoregions** | Level III and IV ecoregion | Static polygons | One diagnostic label per lake | Regional transportability; never a model input |
| **National Lakes Assessment** | Microcystin concentration, detection and field-sampling date | Nationally standardized 2022 field samples | Fixed lake-date aggregation and date matching | Independent biological criterion validation |

## Split governance and outcome sealing

**Table S2:** Final NLA-exclusive split.

| Role | Rows | Approximate lakes | Use |
| --- | --- | --- | --- |
| Fit, 2018–2021 | 130,960 | 1,644 | Preprocessing, concept calibration and gradients |
| Temporal development, 2022 | 37,059 | 1,581 | Checkpoint selection only |
| Spatial development | 8,842 | 201 | Diagnostic reporting only |
| Temporal locked, 2023 | 34,884 | 1,587 | One-time future-year evaluation |
| Spatial locked | 8,813 | 206 | One-time unseen-lake evaluation |
| NLA external, all years | 19,575 | 121 | Excluded before every fit-dependent operation |
| Excluded | 32,014 | 413 | Predeclared non-model rows |

All rows belonging to the 121 project-overlap NLA lakes were moved to the external role across all years. The split notebook loaded lake identity and dates from NLA before model freezing but did not load microcystin outcomes. Fit and temporal-development labels were available during training. Spatial-development, locked and NLA labels were physically separated. Continuous outcomes were represented as missing in sealed roles; class labels used the sentinel −1.

## Feature engineering and reviewed input contract

The production contract retained 186 base variables and generated 440 processed variables. Dynamic features included current values, same-lake lags at 1, 2, 4 and 8 observations, exponentially weighted means with 3- and 8-observation windows, fit-month anomalies and scientifically justified missingness indicators. All generation eligibility, climatologies, imputation medians, means and standard deviations used fit rows only. The final model input contained 354 variables: 313 ecological, 19 context and 22 observation-process variables. Complete feature names, roles, concept assignments, orientations and tensor indices are included as Supplementary Data.

## Ecological concept ontology and formulas

### General formula

For leaf $j$, repeated derivatives of physical quantity $g$ were first combined,

$$u_{ijg} = \frac{\sum_{k \in g} w_{jk} s_{jk} x_{ik}}{\sum_{k \in g} w_{jk}}, \tag{5}$$

where $x_{ik}$ is a fit-standardized feature, $s_{jk}$ makes larger values represent more of the named mechanism, and $w_{jk}$ is the reviewed confidence weight. Quantity groups were then combined,

$$r_{ij} = \frac{\sum_g a_{jg} u_{ijg}}{\sum_g a_{jg}}, \qquad c_{ij}^{*} = \text{logit}^{-1}\left(\frac{r_{ij} - \mu_j}{\sigma_j}\right), \tag{6}$$

with $\mu_j$ and $\sigma_j$ estimated from fit rows. This hierarchy prevents many correlated derivatives of one measurement from outvoting a distinct physical quantity.

## Special seasonal-readiness formula

The seasonal-readiness target combined normalized day length $D$, cyclic day of year ($\sin\theta$, $\cos\theta$), hydrological-season phase $H$ and a low-weight bloom-season prior $B$:

$$r_{\text{season}} = a_D D + a_s \sin\theta + a_c \cos\theta + a_H H + a_B B, \qquad a_B < \max(a_D, a_s, a_c, a_H). \tag{7}$$

The prior supplied weak timing information and could not define the concept by itself.

**Table S3:** Complete active ecological leaves.

| Leaf | Name | Parent | Main evidence classes | Scientific rationale | Role |
| --- | --- | --- | --- | --- | --- |
| **C01a** | Current warmth | Current thermal state | Weekly air and lake temperature | Current metabolic and growth opportunity | Predictive |
| **C01b** | Heat extreme | Current thermal state | High-temperature and degree-day features | Nonlinear heat exposure beyond mean warmth | Predictive |
| **C02a** | Short thermal memory | Thermal memory | Short lags and EWMA3 temperature | Recent accumulated thermal opportunity | Predictive |
| **C02b** | Long thermal memory | Thermal memory | Longer lags and EWMA8 temperature | Persistent thermal history relevant to colony development | Predictive |
| **C03** | Incoming light energy | Light and season | Radiation and light-energy variables | Photosynthetic energy supply | Predictive |
| **C04** | Local seasonal readiness | Light and season | Day length, cyclic day, hydrological quarter | Local phenological timing without treating calendar month as mechanism | Predictive |
| **C05a** | Calm-surface stability | Stability | Calm fraction and low-wind evidence | Surface accumulation and reduced disruption | Predictive |
| **C06a** | Wind disruption | Mixing disruption | Weekly mean, maximum and lagged wind | Physical disruption and vertical redistribution | Predictive |
| **C06b** | Deep-mixing disruption | Mixing disruption | Mixed-layer depth and mixing-depth ratio | Water-column entrainment relative to lake depth | Predictive |
| **C07a** | Streamflow flushing | Current flushing | Streamflow, discharge and anomalies | Washout, dilution and reduced residence | Predictive |
| **C07b** | Runoff/precipitation dilution | Current flushing | Current rain and runoff | Event-scale dilution and mixing distinct from delivery | Predictive |
| **C08a** | Antecedent wet flushing | Antecedent hydrology | Lagged rain, flow and wetness | Hydrological memory and delayed watershed connection | Predictive |
| **C09a** | Land-use source loading | Loading | Agriculture, developed land and watershed source variables | Persistent watershed nutrient/source pressure | Predictive |

| Leaf | Name | Parent | Main evidence classes | Scientific rationale | Role |
| --- | --- | --- | --- | --- | --- |
| **C09b** | Recent nutrient-delivery proxy | Loading | Atmospheric N and recent delivery features | Short-horizon nutrient delivery; not direct phosphorus measurement | Predictive |
| **C10** | Natural buffering/protection | Buffering | Forest, wetland and natural cover | Watershed retention and reduced source connectivity | Predictive |
| **C08b** | Hydrological recovery/drying | Concentration and drying | Recovery and wet-to-dry transitions | Low-confidence hydrological transition state | Diagnostic |
| **C11a** | Evaporative concentration | Concentration and drying | Evaporation and vapour-pressure evidence | Concentration under water loss | Predictive |
| **C11b** | Soil-water dryness | Concentration and drying | Oriented soil-moisture and dryness features | Catchment dryness and reduced dilution | Predictive |
| **C12** | Carbon condition | Carbon | Limited carbon-related features | Incomplete proxy retained for audit | Diagnostic |

## Encoder purpose and trust controls

**Table S4:** Model components and their scientific purpose.

| Component | Inputs and output | Purpose | Trust control |
| --- | --- | --- | --- |
| **Leaf encoder** | Only variables assigned to one ecological leaf; scalar plus two confined dimensions | Estimate named mechanism while retaining within-mechanism state | No cross-concept variables and explicit scalar alignment |
| **Parent aggregator** | Reviewed leaf scalars | Summarize ten broad mechanisms for reporting and detached readout | Confidence-weighted, no duplication in ecological head |
| **Bounded context modulator** | 19 lake-context variables | Modify how a mechanism acts in different lake morphometries | Bounded gates/shifts; no context-only prediction |
| **Protected ecological head** | 17 predictive concept blocks | Predict ecological bloom intensity and warning states | No observation-process variables and no raw-feature bypass |
| **Detached observation-process readout** | Detached ecological predictions and parents plus 22 reliability variables | Predict the satellite-observed state under varying retrieval quality | Zero gradient into ecological encoders or head |
| **Concept-alignment losses** | Learned leaf and parent scalars versus deterministic targets | Stabilize ecological meaning throughout training | Trust-gated checkpoint eligibility |
| **Intervention interface** | Named concept scalar and confined dimensions | Evaluate model sensitivity within a named mechanism | Diagnostic leaves cannot alter prediction |
| **Freeze registry** | Checkpoint, prediction, architecture and policy hashes | Prevent post-evaluation model or seed reselection | Verified before sealed outcomes opened |

## Training and permanent freezing

Three scratch models used seeds 4301–4303, 30 concept-pretraining epochs and up to 260 joint epochs. Fit rows provided gradients; temporal development selected separate ecological-core and -SCINA-BLOOM checkpoints. A fixed utility combined $R^2$ and average precision, but a checkpoint was eligible only when all high-confidence leaf and required-parent trust gates passed. The final prediction was the unweighted mean of all three seeds. Checkpoint and prediction hashes were frozen before locked and NLA labels were loaded.

## Complete predictive results

The paired -SCINA-BLOOM minus ecological-core gains were +0.089 future-year and +0.150 unseen-lake $R^2$, and +0.071 and +0.115 elevated AP. All paired lake-cluster intervals excluded zero. Per-lake metrics, all months, persistence classes, context strata and confidence–coverage curves are supplied in Supplementary Data.

**Table S5:** Principal frozen predictive metrics. AP denotes average precision.

| Output | Evaluation | $R^2$ | Elevated AP | Severe AP |
| --- | --- | --- | --- | --- |
| SCINA-BLOOM | Future year, all months | 0.661 | 0.883 | 0.754 |
| SCINA-BLOOM | Future year, June–October | 0.680 | 0.917 | 0.759 |
| SCINA-BLOOM | Future year, exact seven-day interval | 0.701 | 0.908 | 0.766 |
| SCINA-BLOOM | Unseen lakes, all months | 0.500 | 0.740 | 0.510 |
| SCINA-BLOOM | Unseen lakes, July–September | 0.569 | 0.850 | 0.588 |
| Ecological core | Future year, all months | 0.571 | 0.812 | 0.671 |
| Ecological core | Unseen lakes, all months | 0.350 | 0.625 | 0.435 |

## Mechanism and physical-unit results

**Table S6:** Selected mechanism results used in the Article.

| Question | Future-year result | Unseen-lake result |
| --- | --- | --- |
| **Temperature crossing < 20 to ≥ 22 °C** | +0.091 log intensity | +0.185 log intensity |
| **Current flushing, per SD** | −0.0257 log intensity | −0.0379 log intensity |
| **Antecedent wetness, per SD** | +0.0342 log intensity | +0.0484 log intensity |
| **Warm × loading interaction** | +0.0267 | +0.0417 |
| **Persistence minus background: thermal memory** | +0.0697 | +0.0611 |
| **Persistence minus background: loading** | +0.1525 | +0.1653 |
| **Persistence minus background: buffering** | −0.1276 | −0.1573 |
| **Large-change RMSE gain versus persistence** | −0.162 log units | −0.115 log units |

Automatic causal-graph grades were not used as final claim labels because mediation, latent-confounder survival and formal invariance were not established for every edge. The Article reports transportable directional mechanism candidates and reserves causal proof for interventions.

## External field microcystin results

**Table S7:** Fixed NLA analyses.

| Cohort | Output | Lake-dates/lakes | AP | AUC |
| --- | --- | --- | --- | --- |
| **Primary max/±3 days** | SCINA-BLOOM | 73/72 | 0.743 | 0.693 |
| **Primary max/±3 days** | Ecological core | 73/72 | 0.742 | 0.662 |
| **Sensitivity median/±7 days** | SCINA-BLOOM | 87/86 | 0.720 | 0.715 |
| **Prospective 0–3 days** | SCINA-BLOOM | 57/56 | 0.755 | 0.725 |

The primary cohort contained 40 detections and 33 nondetections. Using the fixed 0.50 probability threshold for the fit-defined elevated bloom class, 19 detections were below the predicted elevated category and 10 nondetections were above it. This quadrant analysis concerns the model’s biomass-state decision and is not a toxin health threshold.

After conditioning on continuous ecological-core intensity and lake context, the strongest repeated external associations involved wind/mixing, weak stability, warm conditions, crop-N or agricultural watershed pressure, and rainfall one week before sampling. Mixing variables increased grouped-cross-validated AP by 0.127 in the primary cohort and 0.071 in the sensitivity cohort. High versus low agricultural watershed pressure produced adjusted risk differences of 0.510 and 0.524 in the primary and prospective cohorts. Future-exposure controls indicated that several dynamic associations represented persistent environmental states rather than localized causal triggers.

## Supplementary Data

The project includes CSV files for dataset provenance, split counts, concept definitions, encoder purposes, predictive results, mechanism estimates, external toxin analyses, claim boundaries and reference metadata. The complete executed feature, concept-routing and result tables is deposited with the final source-data archive.